\documentclass[letterpaper]{article} % DO NOT CHANGE THIS
\usepackage{aaai2027}  % DO NOT CHANGE THIS
\usepackage[hyphens]{url}  % DO NOT CHANGE THIS
\usepackage{graphicx} % DO NOT CHANGE THIS
\usepackage{natbib}  % DO NOT CHANGE THIS AND DO NOT ADD ANY OPTIONS TO IT
\usepackage{caption} % DO NOT CHANGE THIS AND DO NOT ADD ANY OPTIONS TO IT
\usepackage{algorithm}
\usepackage{algorithmic}

\usepackage{newfloat}
\usepackage{listings}
\DeclareCaptionStyle{ruled}{labelfont=normalfont,labelsep=colon,strut=off} % DO NOT CHANGE THIS
\floatstyle{ruled}
\newfloat{listing}{tb}{lst}{}
\floatname{listing}{Listing}

\usepackage{booktabs}

\usepackage{amsfonts}
\usepackage{amsmath}
\usepackage{multirow}
\usepackage{subcaption}
\usepackage{nicematrix}
\usepackage{array}
\newcommand{\ul}{\underline}
\definecolor{gray}{HTML}{EFEFEF}
\title{TAIL: Efficient Task-Specific Fine-Tuning Data Selection via Token-Level Attention-Guided In-Context Learning}
\author{
    Kaiyuan Tian,
    Linbo Qiao\corresponding,
    Gongqingjian Jiang,
    Baihui Liu,
    Yifu Gao,
    Shanshan Li
}
\affiliations{
    PDL Lab, College of Computer Science and Technology, National University of Defense Technology\\
    kyt@nudt.edu.cn, qiao.linbo@nudt.edu.cn
}

\begin{document}

\maketitle

\begin{abstract}
Task-specific fine-tuning improves the practical utility of large language models, but training on the full task dataset can be computationally expensive.
Data selection aims to reduce this cost while preserving downstream performance by selecting a compact training subset. However, existing methods often rely on costly procedures, whose overhead can offset or even exceed the savings from reduced fine-tuning.
To reduce selection overhead while preserving the benefits of data selection, we introduce TAIL, an efficient task-specific fine-tuning data selection framework based on \textbf{\ul T}oken-level \textbf{\ul A}ttention-guided \textbf{\ul I}n-context \textbf{\ul L}earning.
TAIL scores each candidate sample by comparing the target model's teacher-forced log-likelihood of a query response with and without the candidate as a demonstration.
This forward-only comparison utilizes in-context learning as a probe to provide a lightweight token-level utility signal.
Since response tokens differ in their dependence on the candidate demonstration and informativeness, TAIL further aggregates token-level utilities with attention-guided weights, emphasizing response tokens that attend more strongly to the candidate demonstration.
Extensive experiments across various settings show that TAIL improves or matches downstream performance compared with state-of-the-art baselines. TAIL also substantially improves selection efficiency, achieving a 7.16$\times$ speedup in data selection and reducing peak GPU memory usage by 51.45\% in a representative setting.
\end{abstract}

%     \link{Extended version}{https://arxiv.org/abs/1234.12345}

\section{Introduction}
Fine-tuning adapts a pre-trained large language model (LLM) to a specific downstream task, domain, or output format using task-specific data~\cite{howard_universal_2018, ouyang_training_2022, wan_efficient_2024}.
It is a common and effective way to improve practical LLM performance, especially when the target task requires specialized knowledge not adequately covered by pre-training. Parameter-efficient model updates offer a way to reduce adaptation costs~\cite{hu_lora_2022, gao_stabilizing_2024}.
However, as models continue to expand in size, fine-tuning an LLM can still require substantial computational resources and time~\cite{han_parameterefficient_2024, luo_survey_2025}. This motivates data selection for task-specific fine-tuning.

Recent findings suggest that not all samples are equally helpful to the target model, as many may already be easy for it~\cite{zhou_lima_2023, li_quantity_2024}. The key question is: how to identify samples that most improve the target model on a certain task~\cite{zhang_staff_2025, liu_take_2025b, wang_data_2025}.
Existing methods estimate sample utility through intrinsic data quality~\cite{chen_alpagasus_2024, liu_makes_2024}, data diversity~\cite{zheng_coveragecentric_2023, zhang_staff_2025}, or training dynamics~\cite{paul_deep_2021, xia_less_2024}.
However, these methods often require additional training, gradient computation, or other costly procedures. Such overhead can offset the practical benefit of fine-tuning on a smaller subset.

In-context learning (ICL) offers a lighter alternative to probe sample utility~\cite{brown_language_2020, olsson_incontextlearninginductionheads_2022, liu_makes_2022, yang_rico_2026}. If a candidate sample is useful for adapting the target model, then using it as an in-context demonstration should help improve model performance~\cite{dai_why_2023, deutch_incontext_2024}.
Data Whisperer~\cite{wang_data_2025} demonstrates the promise of this direction by evaluating how demonstrations affect query performance and leveraging self-attention to attribute the resulting signal.
However, its generation-based evaluation remains time-consuming, since it requires autoregressive decoding and task-specific metric computation to score candidate samples; we quantify this overhead in Section~\ref{sec:efficiency_analysis}.

Our key insight is that, when each query sample already has a reference response, selection-time answer generation is not necessary for estimating candidate utility. Instead of generating a response and evaluating it with a task-specific metric, we can directly measure whether adding a candidate demonstration increases the target model's teacher-forced log-likelihood of the reference response tokens. This yields a utility signal that is aligned with the supervised fine-tuning objective and avoids the cost of autoregressive decoding.
This comparison raises another design question: how should we leverage the token-level differences in log-likelihood to obtain a sample-level score? A uniform average would neglect an important distinction that response tokens differ in informativeness~\cite{lin_not_2024, pang_token_2025} and in their dependence on the candidate demonstration.
A straightforward intuition is that some tokens mainly encode formatting or simple continuations, while others carry task-specific entities, numerical values, or reasoning steps. Moreover, a log-likelihood gain provides stronger evidence of candidate utility when the token prediction relies more on the candidate.
We therefore utilize attention to the candidate sample as a lightweight dependency signal, giving larger weights to response tokens that attend more strongly to the candidate span, thereby preventing token-level utility signals from being weakened by less informative tokens.

In this paper, we propose TAIL, a task-specific fine-tuning data selection framework based on \textbf{\ul T}oken-level \textbf{\ul A}ttention-guided \textbf{\ul I}n-context \textbf{\ul L}earning.
For each candidate sample, TAIL retrieves a semantically related query sample and constructs paired inputs with and without the candidate demonstration. It then measures the teacher-forced log-likelihood difference for each query response token under the target model and aggregates these token-level utilities with attention-guided weights to obtain the final candidate score.
This design avoids costly procedures, while emphasizing response tokens whose predictions rely more strongly on the candidate demonstration.
Across datasets, model families, and selection budgets, TAIL improves or matches downstream fine-tuning performance in most scenarios. Compared with Data Whisperer, TAIL achieves a 1.28--7.76$\times$ selection-stage speedup and reduces peak GPU memory usage by 49.24--59.54\% across the evaluated settings.

Our contributions can be summarized as follows:

\begin{itemize}
    \item We introduce a teacher-forced token-level utility score that avoids answer generation, gradient computation, and auxiliary training during selection.
    \item We incorporate token-level attention into the aggregation of token utilities, emphasizing query response tokens whose predictions depend more strongly on the candidate demonstration. It enables TAIL to distinguish response tokens that contribute differently to learning signal.
    \item Extensive experiments across multiple tasks, model families, and selection budgets show that TAIL improves or matches downstream performance in most settings, substantially reducing selection time and memory cost.
\end{itemize}

\section{Related Work}

\subsection{Data Selection for Task-Specific Fine-Tuning}
Data selection aims to identify a subset of training samples that maximizes downstream performance within a limited data budget. Existing methods differ mainly in how they approximate this utility.
Data-diversity-based methods preserve coverage of the training distribution~\cite{zheng_coveragecentric_2023, zhang_staff_2025, ling_diversity_2025}, but distributional coverage does not directly indicate whether a data sample improves a particular target model. 
Training-dynamics and gradient-based methods, such as GraNd and EL2N~\cite{paul_deep_2021}, select samples according to optimization-related signals. GraNd uses gradient norms to identify samples with large optimization influence, while EL2N measures the discrepancy between model predictions and reference targets. These methods often require additional forward or backward computation over the candidate pool.
Other methods introduce auxiliary scoring models or target-model verification to improve sample ranking~\cite{liu_makes_2024, zhang_staff_2025, li_superfiltering_2024}, which can make the selection stage expensive.
In contrast, TAIL scores candidates via forward-only in-context likelihood comparisons, thereby avoiding auxiliary training and gradient computation while directly aligning selection with the target model.

\subsection{In-Context Learning for Data Selection}
In-context learning (ICL) provides a natural probe for fine-tuning data selection. %, since samples useful as demonstrations are also valuable for fine-tuning.
Recent studies have further explored the connection between ICL and gradient-based fine-tuning, suggesting that in-context adaptation and parameter update may be closely related~\cite{dai_why_2023, mosbach_few_2023, deutch_incontext_2024}.
These works have motivated ICL-based data selection methods.
Nuggets~\cite{li_oneshot_2024} scores a candidate demonstration by the fraction of anchors whose mean response log-likelihood it improves.
MIWV~\cite{jiang_importanceaware_2026} scores the candidate as a query, prioritizing examples whose own response loss increases with a retrieved demonstration. 
Data Whisperer~\cite{wang_data_2025} builds demonstration-query prompts, evaluates generated answers with task-specific metrics, and uses attention to assign sample-level scores to candidate demonstrations.
This line of work shows that ICL behavior can reveal useful fine-tuning samples. However, the selection process often depends on costly generation and task-specific evaluation, and its sample-level attribution collapses token-level differences in the query response.
TAIL keeps this core intuition while aiming to reduce selection overhead and achieve finer-grained scoring.

\section{Method}

\begin{figure*}[t]
    \centering
    \includegraphics[width=.9\linewidth]{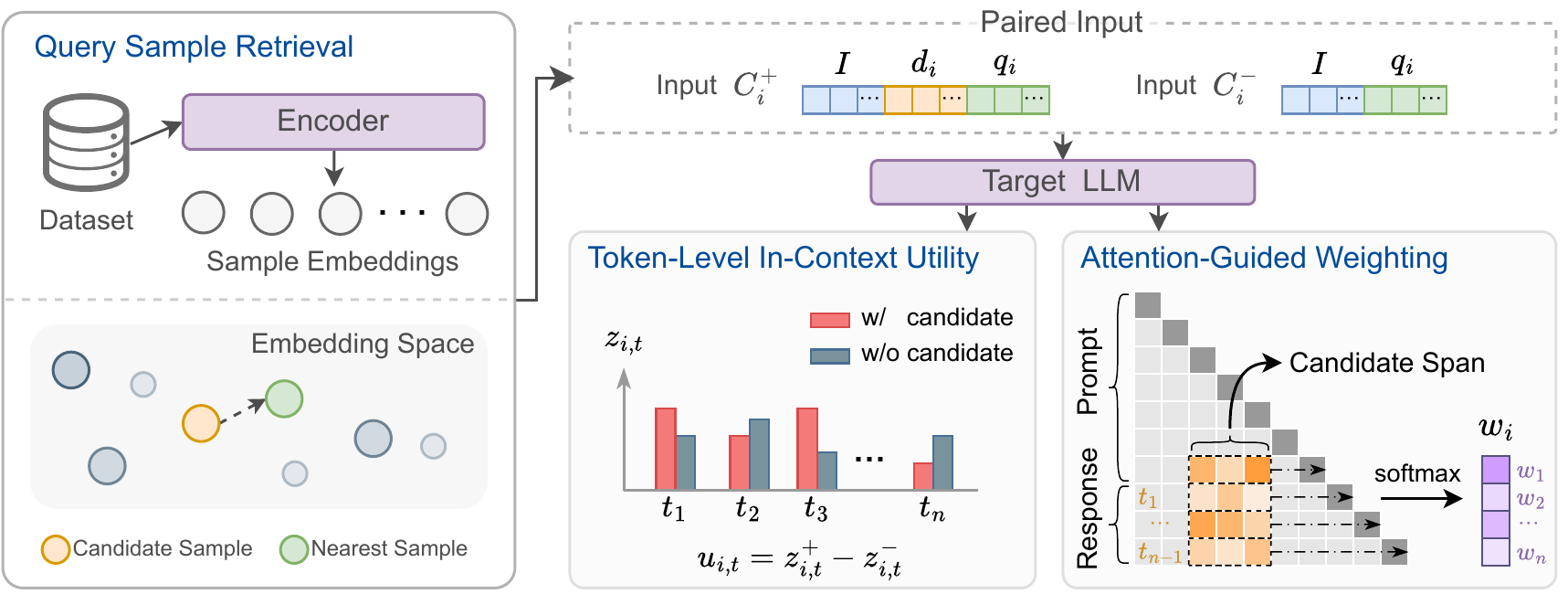}
    \caption{An overview of TAIL. For each candidate sample $d_i$, TAIL retrieves a related query sample $q_i$ and constructs paired inputs. The target model then performs forward computation. The resulting token-level likelihood differences estimate the candidate's marginal utility, and attention-guided weighting aggregates these token utilities into a final selection score.}
    \label{fig:TAIL_workflow}
\end{figure*}

\subsection{Preliminaries}
Let the task-specific training set be $\mathcal{D}=\{(x_i, y_i)\}_{i=1}^N$, where $x_i$ denotes a task input, and $y_i$ denotes the corresponding response. Given a target LLM $\mathcal{M}$ and a selection budget $\rho \in (0,1]$, task-specific fine-tuning data selection aims to choose a subset $\mathcal{D}_{\rho} \subseteq \mathcal{D}$ with $|\mathcal{D}_{\rho}|=\lfloor \rho N \rfloor$ samples.
The selected subset $\mathcal{D}_{\rho}$ should allow the fine-tuned model to achieve performance comparable to that of a model fine-tuned on the complete training set $\mathcal{D}$ when evaluated on the test set $\mathcal{D}_{\mathrm{test}}$.
Let $\mathcal{M}_f(\mathcal{S})$ denote the model obtained by fine-tuning $\mathcal{M}$ on a subset $\mathcal{S}$, and let $\ell(x,y;\mathcal{M}_f(\mathcal{S}))$ be the task-specific loss on an evaluation sample $(x,y)$. The data selection objective can be formulated as:
\begin{equation}
\label{eq:data-selection}
    % \mathcal{D}_{\rho}^{*}=
    \mathop{\arg\min}_{\mathcal{D}' \subseteq \mathcal{D},\ |\mathcal{D}'|=\lfloor \rho N \rfloor}
    \mathbb{E}_{(x,y)\sim \mathcal{D}_{\mathrm{test}}}
    [\ell\left(x,y;\mathcal{M}_f(\mathcal{D}')\right)].
\end{equation}
The key challenge in task-specific fine-tuning data selection is therefore to estimate the utility of each training sample under this budgeted fine-tuning objective. Directly estimating the fine-tuning utility of a candidate sample would require repeatedly fine-tuning the target model on different subsets, which is infeasible.
TAIL approximates this utility through a local in-context comparison. If adding a candidate as a demonstration improves the target model's prediction of a semantically related query response, the candidate is treated as having positive in-context marginal utility.

\subsection{Query Sample Retrieval}
TAIL evaluates a candidate sample through its effect on a related sample. Figure~\ref{fig:TAIL_workflow} gives an overview of TAIL.
For each candidate $d_i=(x_d^{(i)},y_d^{(i)})$, an embedding model $E(\cdot)$ retrieves one sample $q_i=(x_q^{(i)},y_q^{(i)})$ from the same training pool as query sample. It helps evaluate whether the candidate helps the target model to predict the response of a semantically related sample.
TAIL computes similarity from input-side representations and retrieves the nearest sample:
\begin{equation}
\label{eq:calculate-similarity}
    q_i=
    \mathop{\arg\max}_{(x^{(j)},y^{(j)})\in\mathcal{D},\,j\ne i}
    \cos\left(E(x_d^{(i)}), E(x^{(j)})\right).
\end{equation}
Using input-side similarity keeps retrieval independent of response overlap and makes the query construction applicable across tasks. We evaluate far-neighbor and random query variants as ablations to demonstrate the importance of local semantic relatedness for the selection signal in Section~\ref{sec:ablation_study}.
Given $d_i$, $q_i$, and the task instruction $I$, TAIL constructs two paired inputs:
\begin{equation}
\label{eq:paired-input}
    C_i^{+}=
    \left[ I; (x_d^{(i)},y_d^{(i)}); x_q^{(i)} \right],
    \;
    C_i^{-}=
    \left[ I; x_q^{(i)} \right],
\end{equation}
where $C_i^{+}$ includes the candidate as an in-context demonstration, while $C_i^{-}$ removes the candidate. Comparing the target model under these two inputs isolates the marginal contribution of the candidate demonstration to predicting the query response. These two inputs can be batched in implementation to accelerate forward computation.

\subsection{Token-Level In-Context Utility}
Let $T_i$ be the set of token positions corresponding to the query response $y_q^{(i)}$. For each response token $y_{q,t}^{(i)},\, t \in T_i$, TAIL computes the token log-likelihood under the with-candidate and without-candidate inputs:
\begin{equation}
\label{eq:token_log-likelihood}
z_{i,t}^{\pm}
=\log p_{\mathcal M}
\left(
y_{q,t}^{(i)}
\mid C_i^\pm,\;y_{q,<t}^{(i)}
\right),
\end{equation}
where $y_{q,<t}^{(i)}$ denotes the response tokens before the response token position $t$, and $p_{\mathcal{M}}$ is the probability assigned by the model $\mathcal{M}$.
The probabilities are computed under teacher forcing, where each token is scored conditioned on the ground-truth preceding query response tokens rather than on tokens generated by the model.
The token-level in-context utility of candidate $d_i$ for response token position $t$ is defined as:
\begin{equation}
\label{eq:token-level_in-context_utility}
    u_{i,t}=z_{i,t}^{+}-z_{i,t}^{-}.
\end{equation}
A positive $u_{i,t}$ means the candidate demonstration increases the target model's probability for the query response token, while a negative value means the candidate makes that response token less likely.
This likelihood difference is target-model-specific because it is computed by the model that will later be fine-tuned. It connects in-context learning and fine-tuning data selection through a local comparison: a candidate is valuable when adding it as a demonstration improves the target model's prediction of a related response.

The teacher-forced signal is a key source of TAIL's efficiency. Since each query sample in the training pool already comes with a reference response, TAIL can score a candidate by extracting the target model's log probabilities on the reference response tokens. Thus, the selection stage avoids autoregressive answer generation, task-specific evaluation metrics, or additional model updates. 

Computing utility at the token level is important because not all response tokens are equally informative. Some tokens mainly encode generic formatting, common function words, or simple continuations, while others may contain domain terms, numerical values, or reasoning steps.
A sample-level score would collapse these cases into a single coarse signal. TAIL preserves these token-level differences before aggregation, so selection can emphasize the response tokens that are most informative on the current task.

\subsection{Attention-Guided Aggregation}
The token-level utilities $u_{i,t}$ need to be aggregated into one score for candidate $d_i$. A simple average assumes that all query response tokens are equally useful for judging the candidate, but this assumption is too coarse. TAIL instead asks which response tokens attend more strongly to the candidate demonstration. If a token's likelihood improves after adding the candidate and that token also attends strongly to the candidate span, then the token provides stronger evidence about the candidate's in-context utility.

During the same target-model forward computation used to obtain token-level in-context utilities, TAIL extracts the self-attention score matrix $A^{l}$ from a selected transformer layer $l$, as shown in Figure~\ref{fig:TAIL_workflow}. Let $\mathcal{S}_i^{\mathrm{d}}$ denote the token span of the candidate demonstration in $C_i^{+}$. For each query response token $y_{q,t}^{(i)}$, TAIL computes its attention mass by summing over attention heads and candidate token positions:
\begin{equation}
\label{eq:attention-mass}
    a_{i,t}=
    \sum_{j\in\mathcal{S}_i^{\mathrm{d}}}
    \sum_{h=1}^{H} A_{t-1,j}^{l,h}.
\end{equation}
TAIL normalizes these attention masses across query response tokens with a softmax:
\begin{equation}
\label{eq:softmax}
    w_{i,t}=
    \frac{\exp\left(\beta a_{i,t}\right)}
    {\sum_{r \in T_i}\exp\left(\beta a_{i,r}\right)},
\end{equation}
where $\beta$ controls the sharpness of attention-guided weighting. Unless otherwise specified, we set $\beta=5$
in all main experiments.
The final candidate score is computed by:
\begin{equation}
\label{eq:final-score}
    s_i=\sum_{t \in T_i}w_{i,t} \cdot u_{i,t}.
\end{equation}
When $\beta=0$, the attention weights become uniform over response tokens, and TAIL reduces to the mean token-level in-context utility. This gives a direct ablation of whether attention-guided aggregation adds value beyond likelihood-difference scoring alone. After computing $s_i$ for all candidates, TAIL sorts the training set by decreasing score and selects the top $\lfloor \rho N \rfloor$ samples for fine-tuning.

\begin{table*}[t]
\centering
{%
\fontsize{9pt}{10.5pt}\selectfont
\setlength{\tabcolsep}{1mm}
\begin{NiceTabular}{@{}cccccccccccccccccc@{}}
\CodeBefore
  \rowcolor{gray}{3}
  % \rowcolor{tailblue}{9}
  \rowcolor{gray}{10}
  % \rowcolor{tailblue}{15}
  \rowcolor{gray}{16}
  % \rowcolor{tailblue}{22}
\Body
\toprule
\multicolumn{1}{c|}{} &
\multicolumn{6}{c|}{\textbf{BioInstruct}} &
\multicolumn{6}{c|}{\textbf{DialogSum}} &
\multicolumn{5}{c}{\textbf{CLINC150}} \\ 
\cmidrule(l){2-18}

\multicolumn{1}{c|}{\multirow{-2}{*}{\textbf{Method}}} &
0\% & 1\% & 5\% & 10\% & 20\% & \multicolumn{1}{c|}{100\%} &
0\% & 1\% & 5\% & 10\% & 20\% & \multicolumn{1}{c|}{100\%} &
0\% & 5\% & 10\% & 20\% & 100\% \\ 
\midrule

\Block{1-18}{\textbf{Base model: Qwen2.5-7B-Instruct}} \\ 
\midrule
\multicolumn{1}{c|}{Random} &  & 40.48 & 41.55 & 42.31 & 43.15 & \multicolumn{1}{c|}{} &  & 35.13 & 36.90 & 37.70 & 38.43 & \multicolumn{1}{c|}{} &  & 53.02 & 71.12 & 82.15 &  \\
\multicolumn{1}{c|}{GraNd} &  & 33.54 & 35.18 & 38.49 & 41.42 & \multicolumn{1}{c|}{} &  & \ul{36.50} & \textbf{38.59} & \ul{38.63} & \ul{38.80} & \multicolumn{1}{c|}{} &  & 23.58 & 27.98 & 45.91 &  \\
\multicolumn{1}{c|}{EL2N} &  & 36.13 & 38.34 & 39.66 & 40.73 & \multicolumn{1}{c|}{} &  & 34.05 & 36.05 & 36.27 & 37.02 & \multicolumn{1}{c|}{} &  & 48.80 & 70.45 & \ul{83.47} &  \\
\multicolumn{1}{c|}{STAFF} &  & \textbf{41.40} & \textbf{42.89} & \ul{42.80} & \ul{43.31} & \multicolumn{1}{c|}{} &  & 33.98 & 37.68 & 37.69 & 38.08 & \multicolumn{1}{c|}{} &  & \ul{55.02} & 70.84 & 78.60 &  \\
\multicolumn{1}{c|}{DataWhisperer} & \multirow{-4}{*}{18.27} & \ul{41.23} & 42.42 & 42.68 & 43.10 & \multicolumn{1}{c|}{\multirow{-4}{*}{44.43}} & \multirow{-4}{*}{25.54} & 36.44 & 37.85 & 37.94 & 38.46 & \multicolumn{1}{c|}{\multirow{-4}{*}{39.28}} & \multirow{-4}{*}{5.15} & 54.60 & \ul{71.85} & 81.91 & \multirow{-4}{*}{91.16} \\
\multicolumn{1}{c|}{\textbf{TAIL}} &  & 40.87 & \ul{42.64} & \textbf{42.86} & \textbf{43.50} & \multicolumn{1}{c|}{} &  & \textbf{36.51} & \ul{38.32} & \textbf{38.81} & \textbf{38.97} & \multicolumn{1}{c|}{} &  & \textbf{57.71} & \textbf{78.25} & \textbf{83.95} &  \\ 
\midrule

\Block{1-18}{\textbf{Base model: Llama-3-8B-Instruct}} \\ 
\midrule
\multicolumn{1}{c|}{Random} &  & 40.39 & 41.53 & 42.26 & 43.15 & \multicolumn{1}{c|}{} &  & 36.70 & 37.68 & 38.12 & 38.91 & \multicolumn{1}{c|}{} &  & 62.38 & 76.26 & 83.28 &  \\
\multicolumn{1}{c|}{GraNd} &  & 21.67 & 34.51 & 36.61 & 41.09 & \multicolumn{1}{c|}{} &  & 36.31 & \textbf{38.94} & \textbf{39.71} & \textbf{40.38} & \multicolumn{1}{c|}{} &  & 38.65 & 55.87 & 70.51 &  \\
\multicolumn{1}{c|}{EL2N} &  & 36.95 & 38.75 & 40.18 & 41.48 & \multicolumn{1}{c|}{} &  & 36.13 & 37.03 & 37.95 & 38.82 & \multicolumn{1}{c|}{} &  & 53.58 & 69.51 & 82.42 &  \\
\multicolumn{1}{c|}{DataWhisperer} & \multirow{-3}{*}{20.47} & \ul{40.65} & \ul{42.01} & \ul{42.77} & \ul{43.54} & \multicolumn{1}{c|}{\multirow{-3}{*}{44.88}} & \multirow{-3}{*}{18.70} & \ul{36.73} & 38.00 & 38.43 & 39.09 & \multicolumn{1}{c|}{\multirow{-3}{*}{40.04}} & \multirow{-3}{*}{10.71} & \ul{64.76} & \ul{77.45} & \ul{83.89} & \multirow{-3}{*}{91.45} \\
\multicolumn{1}{c|}{\textbf{TAIL}} &  & \textbf{41.73} & \textbf{42.83} & \textbf{43.47} & \textbf{43.88} & \multicolumn{1}{c|}{} &  & \textbf{38.49} & \ul{38.02} & \ul{38.56} & \ul{39.37} & \multicolumn{1}{c|}{} &  & \textbf{70.75} & \textbf{81.80} & \textbf{86.73} &  \\ 
\midrule

\Block{1-18}{\textbf{Base model: Mistral-Nemo-Instruct}} \\ 
\midrule
\multicolumn{1}{c|}{Random} &  & \ul{41.48} & 42.04 & 42.97 & 43.31 & \multicolumn{1}{c|}{} &  & 37.56 & 38.87 & 39.11 & 39.75 & \multicolumn{1}{c|}{} &  & 64.67 & 76.33 & 83.49 &  \\
\multicolumn{1}{c|}{GraNd} &  & 32.03 & 36.01 & 37.66 & 41.17 & \multicolumn{1}{c|}{} &  & \textbf{39.35} & \textbf{40.05} & \textbf{39.86} & \textbf{40.50} & \multicolumn{1}{c|}{} &  & 42.51 & 51.45 & 65.11 &  \\
\multicolumn{1}{c|}{EL2N} &  & 37.84 & 38.61 & 40.37 & 41.49 & \multicolumn{1}{c|}{} &  & 37.63 & 38.58 & 38.82 & 38.91 & \multicolumn{1}{c|}{} &  & 56.91 & 70.55 & 82.62 &  \\
\multicolumn{1}{c|}{STAFF} &  & 40.75 & \textbf{42.84} & \textbf{43.39} & 43.35 & \multicolumn{1}{c|}{} &  & 37.55 & 39.15 & 39.01 & 39.61 & \multicolumn{1}{c|}{} &  & 61.16 & 72.22 & 79.36 &  \\
\multicolumn{1}{c|}{DataWhisperer} & \multirow{-4}{*}{23.93} & 41.19 & 41.95 & 42.70 & \ul{43.36} & \multicolumn{1}{c|}{\multirow{-4}{*}{45.13}} & \multirow{-4}{*}{24.43} & \multicolumn{1}{r}{38.71} & \multicolumn{1}{r}{\ul{39.86}} & \multicolumn{1}{r}{39.55} & \multicolumn{1}{r}{39.68} & \multicolumn{1}{c|}{\multirow{-4}{*}{40.37}} & \multirow{-4}{*}{8.82} & \ul{64.68} & \ul{77.01} & \ul{83.95} & \multirow{-4}{*}{91.09} \\
\multicolumn{1}{c|}{\textbf{TAIL}} &  & \textbf{42.13} & \ul{42.72} & \ul{43.33} & \textbf{44.35} & \multicolumn{1}{c|}{} &  & \ul{39.18} & 39.03 & \ul{39.68} & \ul{40.11} & \multicolumn{1}{c|}{} &  & \textbf{72.44} & \textbf{81.47} & \textbf{85.25} &  \\ 
\bottomrule
\end{NiceTabular}%
}
\caption{Performance comparison of data selection methods across datasets, models and selection budgets. The 0\% column reports the base model without fine-tuning, while the 100\% column reports full-data fine-tuning.}
\label{tab:main}
\end{table*}

\section{Experiments}
\label{sec:experiments}

\subsection{Experimental Setup}
In this section, we provide basic information on the experimental settings.
All fine-tuning experiments are conducted on 2 NVIDIA H100 80G GPUs.
For query sample retrieval, TAIL uses Harrier-OSS-v1-0.6B as the default embedding model.
For performance-related experiments, we report the average results over three independent runs.
More detailed settings are provided in Appendix~\ref{sec:experimental_details}.

\paragraph{Datasets.}
We evaluate biomedical question answering on BioInstruct~\cite{tran_bioinstruct_2024}, dialogue summarization on DialogSum~\cite{chen_dialogsum_2021}, and intent classification on CLINC150~\cite{larson_evaluation_2019}. For CLINC150, all methods use the same near-equal per-label quotas at each budget.

\paragraph{Base Models.}
We adopt three widely used open-source LLMs: Qwen2.5-7B-Instruct~\cite{qwen_qwen25_2025}, Llama-3-8B-Instruct~\cite{grattafiori_llama_2024a}, and Mistral-Nemo-Instruct-2407~\cite{jiang_mistral_2023a}.
These models cover different model families and architectures, allowing us to evaluate whether the method remains effective across target models. Unless otherwise specified, the same model is used both for data selection and fine-tuning.

\paragraph{Baselines.}
We compare TAIL with representative data selection methods:
(1) Random selection, which selects a subset via random sampling;
(2) GraNd~\cite{paul_deep_2021}, which scores samples by gradient norms;
(3) EL2N~\cite{paul_deep_2021}, which selects samples according to discrepancies between model predictions and reference targets;
(4) STAFF~\cite{zhang_staff_2025}, which uses a smaller model to estimate data importance and allocates selection budgets across data regions with target-model verification. STAFF is excluded from the Llama-3-8B-Instruct experiments since it requires a smaller variant within its model family;
(5) Data Whisperer~\cite{wang_data_2025}, an ICL-based method that scores samples by evaluating their effect on query performance and attributes the resulting score using self-attention mechanism. In some charts, we abbreviate this method as ``DW''.
We also include full-data fine-tuning as an empirical reference when available.

\paragraph{Fine-Tuning and Evaluation.}
After data selection, each selected subset is used to fine-tune the same target model with an identical training configuration.
For fine-tuning, we train LoRA~\cite{hu_lora_2022} adapters for 5 epochs with a learning rate of 1e-4. We use AdamW with linear warmup and cosine decay, bf16 mixed precision, and an effective batch size of 8.
We evaluate BioInstruct and DialogSum with ROUGE-L~\cite{lin_rouge_2004}. For CLINC150, we use exact-match accuracy over intent labels.

\subsection{Main Results}
Table~\ref{tab:main} reports the performance of TAIL and baseline methods across datasets, base models, and selection budgets.
Overall, TAIL improves or matches the strongest baseline in most settings, with consistent gains on BioInstruct and CLINC150. This demonstrates the effectiveness of TAIL, which leverages token-level in-context utility to select task-specific fine-tuning data.

The benefits of TAIL vary by task type. For BioInstruct, TAIL outperforms Data Whisperer across nearly all model and budget settings and achieves the best results at larger budgets for all three backbones. Biomedical question answering involves many domain-specific entities and knowledge-bearing response tokens, so preserving token-level utility helps identify samples that improve predictions of informative content.
On CLINC150, TAIL achieves the best performance across all base models and selection budgets. The gains are especially clear at small budgets, indicating that TAIL effectively selects subsets that preserve discriminative intent information.
On DialogSum, TAIL outperforms Data Whisperer in most settings.
GraNd achieves a higher mean than TAIL in 8 of the 12 settings, while requiring more peak GPU memory and longer data selection time on DialogSum (see Section~\ref{sec:efficiency_analysis}). 
The gap among top-performing methods is smaller on this dataset, likely because many dialogue samples provide broadly useful supervision for learning general summarization patterns.

In low-budget settings, each selected sample should contribute task-relevant supervision to the target model. TAIL directly measures whether a candidate demonstration improves the target model's likelihood over the response tokens for a related query sample, closely aligning the selection criterion with the desired fine-tuning utility. This alignment helps explain TAIL's consistent gains over baseline methods under small budgets.

Another observation is that the relative benefit of selection becomes smaller as the budget increases. As the selection budget increases, all methods are exposed to a larger portion of the training distribution, hence reducing the performance gap between selection strategies.
Nevertheless, TAIL often remains competitive and approaches the full-data fine-tuning reference, showing that its selected subsets retain much of the utility of the complete training set. This supports the claim that TAIL can reduce the data requirements for task-specific fine-tuning  while preserving downstream performance.

\subsection{Efficiency Analysis}
\label{sec:efficiency_analysis}
\begin{figure}[t]
    \centering
    \includegraphics[width=1.0\linewidth]{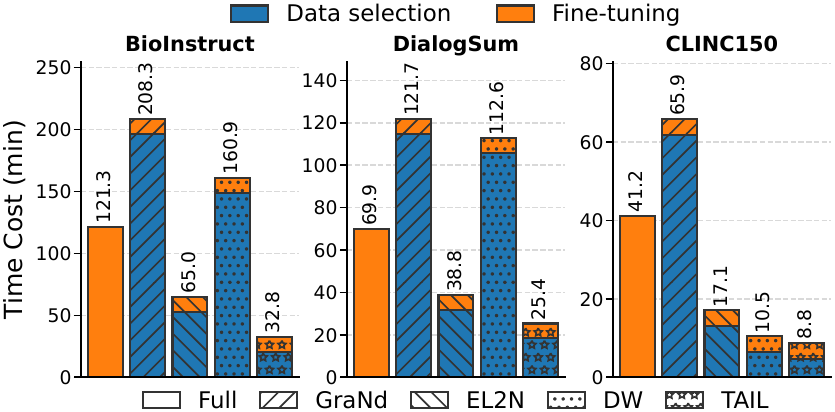}
    \caption{Time overhead breakdown of different data selection methods under selection budget $\rho=10\%$ with Llama-3-8B-Instruct. Each bar shows the total time cost in minutes, decomposed into data selection and fine-tuning time.}
    \label{fig:time_breakdown_llama}
\end{figure}

Beyond downstream performance, a practical data selection method should keep the selection stage efficient. If selection itself is too expensive, the benefit of fine-tuning on a smaller subset can be offset by the cost of selection.
% Although fine-tuning itself still requires training-time memory, this cost is shared by all selection methods under the same fine-tuning configuration. The key question is whether the selection method adds an additional memory bottleneck before fine-tuning.
We compare different methods in terms of wall-clock time and peak GPU memory consumption. 
Figure~\ref{fig:time_breakdown_llama} reports the time overhead breakdown with Llama-3-8B-Instruct under selection budget $\rho=10\%$, while the corresponding results for other base models are provided in Appendix~\ref{sec:additional_time_overhead_results}.
Table~\ref{tab:memory_cost} reports peak GPU memory consumption across datasets and base models.

TAIL shows a clear advantage in total time cost. Compared with gradient-based methods such as GraNd, TAIL avoids backpropagation for each candidate sample. Compared with Data Whisperer, TAIL does not require answer generation or task-metric computation during selection. Instead, it scores each candidate through teacher-forced log-likelihood comparison and leverages attention from the same forward pass for aggregation. This design makes it substantially cheaper, resulting in the lowest total time cost across the three datasets shown in Figure~\ref{fig:time_breakdown_llama}.
Full-data fine-tuning has no selection overhead but requires training on the entire dataset, while selection-based methods trade additional preprocessing time for reduced fine-tuning time.
TAIL achieves a favorable balance. For example, on BioInstruct, TAIL is 7.16$\times$ faster than Data Whisperer in the selection stage while maintaining stronger downstream performance as shown in Table~\ref{tab:main}. This indicates that TAIL improves the quality-cost trade-off of task-specific data selection.

\begin{figure}[t]
    \centering
    \includegraphics[width=1.0\linewidth]{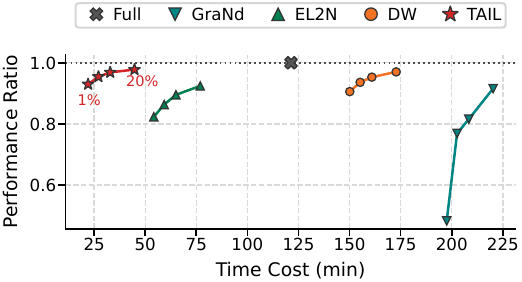}
    \caption{Quality-cost trajectory on BioInstruct with Llama-3-8B-Instruct. Each line traces one selection method across selection budgets. Numbers annotate the smallest and largest budgets for TAIL; budgets increase along each trajectory.}
    \label{fig:quality_cost_tradeoff_llama_bioinstruct}
\end{figure}

Figure~\ref{fig:quality_cost_tradeoff_llama_bioinstruct} further examines this trade-off across selection budgets on BioInstruct. The x-axis reports the total time cost, including data selection and fine-tuning, and the y-axis reports performance normalized to full-data fine-tuning. Points closer to the upper-left region correspond to higher downstream performance at lower cost. 
TAIL shows a favorable quality-cost trajectory: at the smallest budget, it already recovers much of the full-data performance while using far less time, and increasing the budget improves performance without approaching the cost of the baselines.
In contrast, Data Whisperer reaches comparable performance only at a much higher cost, largely due to generation during selection and task-metric evaluation. In addition, training-dynamics-based methods either incur greater scoring overhead or yield weaker performance on similar budgets. 

TAIL is also memory efficient. As shown in Table~\ref{tab:memory_cost}, TAIL consistently uses the lowest or second-lowest peak GPU memory in all settings. The advantage is especially clear for BioInstruct and DialogSum, where longer input-output sequences amplify the memory efficiency of TAIL.
By contrast, CLINC150 is a short-label classification task with relatively short input-output sequences. Since GraNd requires a backward pass to compute per-sample gradient norms, its peak memory is mainly driven by the activations retained during backpropagation, which scale with sequence length. Therefore, on CLINC150, the shorter sequence length can reduce GraNd's activation memory to yield slightly lower peak memory.
However, TAIL remains close to the lowest memory cost while achieving strong downstream performance. These results show that TAIL does not obtain its accuracy gains by increasing resource usage.

The efficiency advantage comes from TAIL's scoring mechanism. Since TAIL only requires forward passes with paired inputs, it avoids the memory overhead of storing gradients and auxiliary training. Because the response to the query sample is already available, it also avoids autoregressive generation during selection. Attention-guided aggregation is computed from attention matrices produced by the same forward pass, which slightly increases selection time (see Table~\ref{tab:weighting_selection_time}).
Overall, TAIL provides a practical selection procedure that improves fine-tuning performance while keeping both time and memory costs low.

\begin{table}[t]
\centering
{%
\fontsize{9pt}{10.5pt}\selectfont
\setlength{\tabcolsep}{1mm}
\begin{NiceTabular}{@{}ccccc@{}}
\toprule
\textbf{Model} & \textbf{Method} & \textbf{BioInstruct} & \textbf{DialogSum} & \textbf{CLINC150} \\ \midrule
\multirow{5}{*}{\begin{tabular}[c]{@{}c@{}}Qwen2.5-7B\\ -Instruct\end{tabular}} & GraNd & \ul{27.24} & \ul{26.34} & \textbf{15.21} \\
 & EL2N & 38.74 & 42.61 & 16.85 \\
 & STAFF & 36.18 & 39.40 & 19.81 \\
 & DW & 36.72 & 42.52 & 35.94 \\
 & \textbf{TAIL} & \textbf{18.64} & \textbf{20.54} & \ul{15.45} \\ \midrule
\multirow{4}{*}{\begin{tabular}[c]{@{}c@{}}Llama-3-8B\\ -Instruct\end{tabular}} & GraNd & \ul{27.99} & \ul{27.78} & \textbf{15.78} \\
 & EL2N & 39.18 & 43.05 & 17.29 \\
 & DW & 38.83 & 45.76 & 38.68 \\
 & \textbf{TAIL} & \textbf{18.85} & \textbf{20.34} & \ul{16.21} \\ \midrule
\multirow{5}{*}{\begin{tabular}[c]{@{}c@{}}Mistral-Nemo\\ -Instruct\end{tabular}} & GraNd & 39.40 & 39.75 & \textbf{23.82} \\
 & EL2N & 33.66 & 35.40 & 24.20 \\
 & STAFF & \ul{31.93} & \ul{32.01} & 28.42 \\
 & DW & 59.52 & 60.06 & 59.49 \\
 & \textbf{TAIL} & \textbf{26.73} & \textbf{28.25} & \ul{24.07} \\ \bottomrule
\end{NiceTabular}%
}
\caption{Comparison of peak GPU memory usage (GB) in the selection stage across different data selection methods.}
\label{tab:memory_cost}
\end{table}

\subsection{Ablation Study}
\label{sec:ablation_study}
We conduct ablation studies to validate the key components of TAIL, including the embedding model for query retrieval, the query retrieval strategy, the attention-guided aggregation mechanism, and the choice of attention layer. These experiments use the same fine-tuning and evaluation settings as the main experiments.

\begin{figure}[t]
    \centering
    \begin{subfigure}{1\columnwidth}
        \centering
        \includegraphics[width=\linewidth]{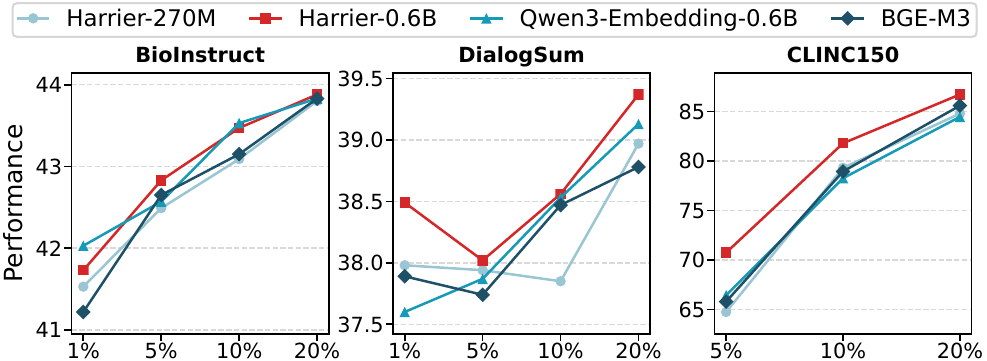}
        \caption{Performance of TAIL across embedding models.}
        \label{fig:embedding_model_ablation}
    \end{subfigure}
    \begin{subfigure}{1\columnwidth}
        \centering
        \includegraphics[width=\linewidth]{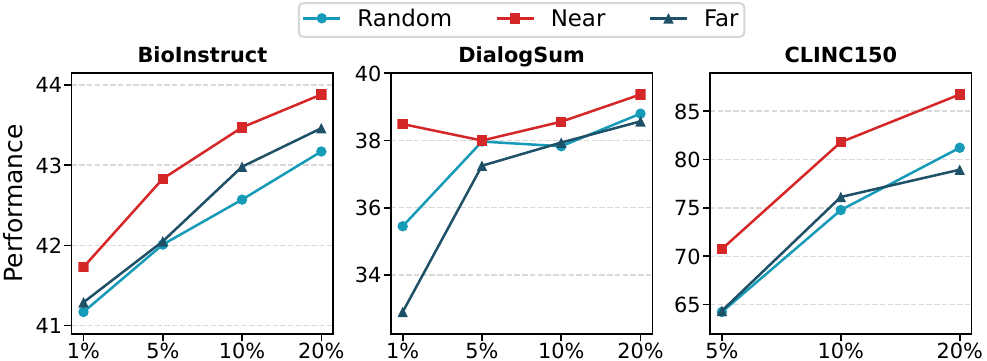}
        \caption{Performance of TAIL across query retrieval strategies.}
        \label{fig:query_retrieval_strategy_ablation}
    \end{subfigure}
    \caption{Ablation study on (a) embedding models and (b) query retrieval strategies using Llama-3-8B-Instruct.}
    \label{fig:ablation_01_02}
\end{figure}

\paragraph{Ablation on Embedding Models.}
To understand how the embedding model affects query sample retrieval in TAIL, we compare several embedding backbones across different selection budgets, including Harrier-OSS-v1 (270M and 0.6B)~\cite{harrier-oss-v1}, Qwen3-Embedding-0.6B~\cite{zhang_qwen3embedding_2025}, and BGE-M3~\cite{chen_m3embedding_2024}.
As shown in Figure~\ref{fig:embedding_model_ablation}, TAIL is generally robust across embedding model choices, with modest performance differences across datasets.
Among the evaluated models, Harrier-OSS-v1-0.6B achieves the best overall results in most settings, while Qwen3-Embedding-0.6B is particularly strong on BioInstruct and remains competitive at larger budgets. Smaller embedding models such as Harrier-OSS-v1-270M still provide effective retrieval signals, whereas BGE-M3 is slightly weaker overall.
These results suggest that TAIL is robust to the choice of embedding model, provided the retrieval model captures task-relevant semantic similarity. 

\paragraph{Ablation on Query Retrieval Strategies.}
We next examine whether local semantic relatedness is necessary for the in-context utility signal. As shown in Figure~\ref{fig:query_retrieval_strategy_ablation}, retrieving the nearest semantic neighbor consistently yields the best performance across all datasets and selection budgets.
By contrast, far-neighbor retrieval is generally less reliable. It performs notably worse on DialogSum, especially under the 1\% budget, and can fall below random-query retrieval on CLINC150 at the 20\% budget.
With one query per candidate, a semantically related query is more likely to test information that the candidate can provide. Low gain on an unrelated query can instead reflect a mismatch between candidate and query. 
These results indicate that TAIL benefits from evaluating each candidate against a semantically related query instance, making the token-level utility signal more informative and better aligned with the task.

\paragraph{Effect of Attention-Guided Aggregation.}
To examine whether attention-guided aggregation improves performance over directly averaging token-level in-context utility scores, we conduct experiments across datasets and selection budgets on Llama-3-8B-Instruct.
As shown in Table~\ref{tab:attention_layer_ablation}, across most datasets and budgets, TAIL without attention-guided aggregation (w/o AGA) outperforms Random, and incorporating attention weights generally improves performance over w/o AGA.
These results suggest that token-level utility alone already provides an effective selection signal, while attention-guided aggregation further improves the score by emphasizing query response tokens that make stronger use of the candidate demonstration.

\paragraph{Ablation on Attention Layers.}
Since attention-guided aggregation uses self-attention from the target model, we further examine how sensitive TAIL is to the layer from which the attention signal is extracted on Llama-3-8B-Instruct.
Table~\ref{tab:attention_layer_ablation} compares shallow, middle, and deep layers. Shallow-layer attention improves over w/o AGA on BioInstruct and DialogSum, but it is less reliable on CLINC150 and is never the best variant. This suggests that early attention patterns can capture candidate-query interactions, but may still be dominated by lexical or formatting dependencies that are not always aligned with fine-tuning utility.
Middle-layer attention provides the most stable aggregation signal, as it outperforms w/o AGA across all settings and achieves the best result under most budgets. Deep-layer attention is also competitive and works best in several settings, but it is less consistent than middle-layer attention.
More results on Qwen2.5-7B-Instruct are provided in Appendix~\ref{sec:layer_choice_and_selection_time_for_aga}.
Overall, these results support the use of non-shallow attention for aggregating token-level utility. They also indicate that TAIL is not limited to a narrow choice of layers, as middle and deep attention provide useful information for attention-guided weighting, with middle-layer attention serving as a strong and stable default.

\begin{table}[t]
\centering
{%
\fontsize{9pt}{10.5pt}\selectfont
\setlength{\tabcolsep}{0.90mm}
\begin{tabular}{@{}cc|ccccc@{}}
\toprule
\multirow{2}{*}{\textbf{Dataset}} & \multirow{2}{*}{\textbf{Budget}} & \multirow{2}{*}{Random} & \multicolumn{4}{c}{TAIL} \\ \cmidrule(l){4-7} 
 &  &  & w/o AGA & Shallow & Middle & Deep \\ \midrule
\multirow{4}{*}{BioInstruct} & 1\% & 40.39 & 40.45 & \ul{41.63} & \textbf{41.73} & 41.47 \\
 & 5\% & 41.53 & 42.14 & 42.35 & \textbf{42.83} & \ul{42.82} \\
 & 10\% & 42.26 & 43.08 & \ul{43.22} & \textbf{43.47} & 43.21 \\
 & 20\% & 43.15 & 43.40 & 43.45 & \textbf{43.88} & \ul{43.49} \\ \midrule
\multirow{4}{*}{DialogSum} & 1\% & 36.70 & 38.00 & \ul{38.31} & \textbf{38.49} & 37.87 \\
 & 5\% & 37.68 & 37.92 & \ul{38.24} & 38.02 & \textbf{38.34} \\
 & 10\% & 38.12 & 38.35 & 38.51 & \ul{38.56} & \textbf{38.64} \\
 & 20\% & 38.91 & 38.67 & \ul{39.25} & \textbf{39.37} & 38.46 \\ \midrule
\multirow{3}{*}{CLINC150} & 5\% & 62.38 & 67.72 & 68.22 & \textbf{70.75} & \ul{68.56} \\
 & 10\% & 76.26 & 80.92 & 80.05 & \ul{81.80} & \textbf{82.05} \\
 & 20\% & 83.28 & 83.82 & 83.40 & \textbf{86.73} & \ul{83.87} \\ \bottomrule
\end{tabular}%
}
\caption{Ablation study of attention-guided aggregation and attention layer choice on Llama-3-8B-Instruct. Here, ``w/o AGA'' denotes TAIL without attention-guided aggregation.}
\label{tab:attention_layer_ablation}
\end{table}

\section{Conclusion}
In this work, we propose TAIL, a lightweight data selection framework that utilizes in-context learning as a probe for task-specific fine-tuning utility.
TAIL is based on the observation that, when query samples already have reference responses, candidate utility can be estimated without selection-time answer generation. 
Instead, TAIL performs a forward-only teacher-forced log-likelihood comparison with and without the candidate demonstration.
This comparison produces token-level utility signals, which are then aggregated with attention-guided weights to emphasize response tokens that depend more strongly on the candidate demonstration.
Consequently, TAIL provides a fine-grained, target-model-specific signal for efficiently identifying helpful fine-tuning samples.
Extensive experiments across various settings show that TAIL selects subsets that achieve strong downstream performance while substantially reducing selection cost.
Ablation studies further confirm the importance of evaluating candidates on semantically related query samples and attention-guided weighting, while efficiency analysis shows that TAIL achieves a favorable quality-cost trade-off without expensive auxiliary procedures.

\section*{Acknowledgments}
We thank our colleagues for their helpful discussions and support.
We are grateful to the anonymous reviewers for their time, careful reading, and constructive feedback.

\bibliography{aaai2027}


\clearpage
\appendix
\section{Experimental Details}
\label{sec:experimental_details}

\subsection{Dataset Details}
Table~\ref{tab:dataset_split_statistics} summarizes the datasets used in our experiments. Since BioInstruct does not provide separate validation and test splits, we split the original dataset into training and test sets with a 9:1 ratio and use the training split for data selection and fine-tuning. DialogSum and CLINC150 follow their official train/validation/test splits.
For BioInstruct and DialogSum, we evaluate budgets of 1\%, 5\%, 10\%, and 20\% in the main experiments. For CLINC150, we report results at 5\%, 10\%, and 20\% selection budgets in the main results. Since CLINC150 contains 151 intent classes, a 1\% subset contains too few samples to cover the label space. Under this budget, performance is largely affected by class coverage rather than the quality of the ranking produced by a selection method.
For TAIL, data selection is performed using only the training set. For baseline methods, we follow their original implementation settings and use the data splits required by each method when applicable.

\begin{table}[h]
\centering
{%
\fontsize{9pt}{10.5pt}\selectfont
\setlength{\tabcolsep}{2mm}
\begin{tabular}{@{}ccccc@{}}
\toprule
\textbf{Dataset} & \textbf{Task} & \textbf{Train} & \textbf{Validation} & \textbf{Test} \\ \midrule
BioInstruct & Biomedical QA & 22,504 & - & 2,501 \\ \midrule
DialogSum & \begin{tabular}[c]{@{}c@{}}Dialogue\\ summarization\end{tabular} & 12,460 & 500 & 1,500 \\ \midrule
CLINC150 & \begin{tabular}[c]{@{}c@{}}Intent\\ classification\end{tabular} & 7,600 & 3,100 & 5,500 \\ \bottomrule
\end{tabular}%
}
\caption{Dataset split statistics.}
\label{tab:dataset_split_statistics}
\end{table}

\subsection{Fine-Tuning Details}
\label{sec:finetuning_details}
After data selection, each selected subset is used to fine-tune the target model under the same training configuration. This keeps the performance differences mainly attributed to the selected data rather than to different fine-tuning settings.
For each dataset, selection method, base model, and selection budget, we fine-tune the target model for 5 epochs with a learning rate of 1e-4. We use 2 GPUs, a per-device batch size of 2, and gradient accumulation steps of 2 to maintain a global batch size of 8.
We use the AdamW optimizer and a learning-rate scheduler with linear warmup and cosine decay. All fine-tuning experiments are conducted with bf16 mixed precision.
We use parameter-efficient fine-tuning with LoRA~\cite{hu_lora_2022}. The LoRA rank and scaling factor are set to 8 and 16, respectively. LoRA adapters are applied to \texttt{q\_proj}, \texttt{k\_proj}, \texttt{v\_proj}, \texttt{o\_proj} modules.

\subsection{Prompt Template for Data Selection}
\label{sec:propmt_template}

We provide the prompt templates used during the data selection stage for reproducibility, as shown in Tables~\ref{tab:selection_prompts_01} and~\ref{tab:selection_prompts_02}.
These prompts are used to evaluate candidate demonstrations by asking the model to answer a query sample conditioned on a selected candidate as a demonstration.
For each dataset, the prompt consists of four parts: (1) task instruction, (2) in-context demonstration, (3) query sample, and (4) output constraints.
We omit model-specific chat control tokens for readability. In implementation, each prompt is wrapped with the official chat template of the corresponding backbone model. The same semantic prompt content is used across models.

\section{Additional Experiments}
\label{sec:additional_experiments}

\subsection{Sensitivity Analysis of Temperature $\beta$}
\label{sec:beta_sensitivity}
The attention temperature $\beta$ in Equation~\ref{eq:softmax} controls how sharply the attention mass is converted into token aggregation weights. Smaller values produce smoother aggregation weights, while larger values concentrate the final score on tokens with higher attention mass.
As shown in Table~\ref{tab:beta_ablation}, TAIL performs consistently well with moderate values of $\beta$. In particular, $\beta=5$ achieves the best result in most settings across the three datasets and selection budgets, while $\beta=1$ and $\beta=10$ often remain competitive. This suggests that TAIL does not require aggressive tuning of the attention temperature. A small $\beta$ is sufficient to use attention as a soft token-importance signal.
Very large values of $\beta$ tend to hurt performance more under smaller selection budgets. A small budget makes the selected subset highly sensitive to the top of the ranking, while an overly high temperature amplifies noisy attention peaks and perturbs candidate scores.
This effect is less severe at larger budgets because more examples are retained. We use $\beta=5$ as a default value across datasets and budgets in the main experiments.

\begin{table}[h]
\centering
{%
\fontsize{9pt}{10.5pt}\selectfont
\setlength{\tabcolsep}{1mm}
\begin{tabular}{@{}cc|cccccc@{}}
\toprule
\multirow{2}{*}{\textbf{Dataset}} & \multirow{2}{*}{\textbf{Budget}} & \multicolumn{6}{c}{$\beta$} \\ \cmidrule(l){3-8} 
 &  & 1 & 5 & 10 & 100 & 500 & 1000 \\ \midrule
\multirow{4}{*}{BioInstruct} & 1\% & 41.49 & \textbf{41.73} & \ul{41.59} & 40.76 & 40.46 & 40.27 \\
 & 5\% & 42.50 & \textbf{42.83} & \ul{42.63} & 42.19 & 42.22 & 42.40 \\
 & 10\% & 43.29 & \textbf{43.47} & 43.29 & \ul{43.46} & 43.00 & 43.21 \\
 & 20\% & 43.79 & \ul{43.88} & 43.79 & \textbf{43.95} & 43.65 & 43.80 \\ \midrule
\multirow{4}{*}{DialogSum} & 1\% & \ul{38.48} & \textbf{38.49} & 38.37 & 37.56 & 36.97 & 36.90 \\
 & 5\% & \textbf{38.23} & 38.02 & 37.89 & 37.87 & 38.04 & \ul{38.09} \\
 & 10\% & \textbf{38.61} & 38.56 & 38.48 & \ul{38.60} & 38.22 & 38.51 \\
 & 20\% & 38.63 & \textbf{39.37} & 38.42 & 39.08 & 39.15 & \ul{39.23} \\ \midrule
\multirow{3}{*}{CLINC150} & 5\% & \ul{68.55} & \textbf{70.75} & 67.93 & 61.22 & 61.56 & 61.53 \\
 & 10\% & \ul{81.02} & \textbf{81.80} & 80.53 & 74.69 & 73.60 & 73.65 \\
 & 20\% & 82.18 & \textbf{86.73} & \ul{82.87} & 81.78 & 80.11 & 79.69 \\ \bottomrule
\end{tabular}%
}
\caption{Sensitivity analysis of the attention temperature $\beta$ in TAIL with Llama-3-8B-Instruct.}
\label{tab:beta_ablation}
\end{table}

\begin{figure*}[t]
    \centering
    \includegraphics[width=0.49\linewidth]{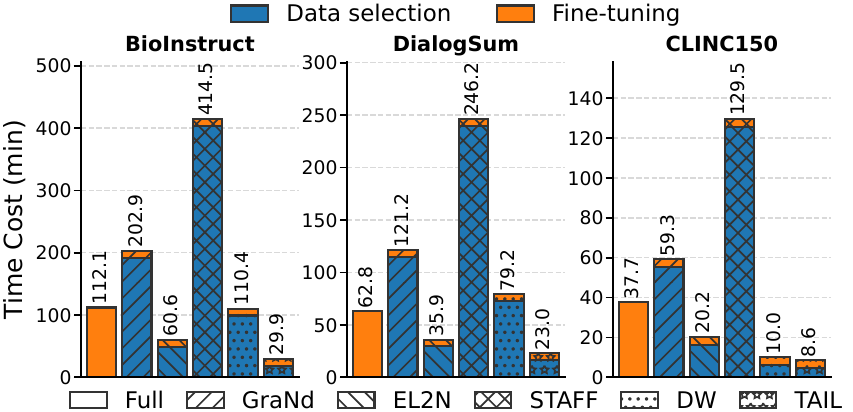}
    \includegraphics[width=0.49\linewidth]{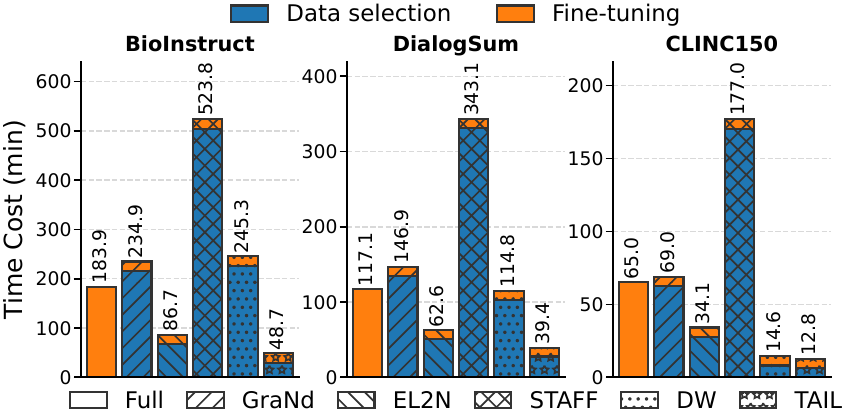}
    \caption{Time overhead breakdown of different data selection methods with Qwen2.5-7B-Instruct (left) and Mistral-Nemo-Instruct (right). Each bar reports the total time cost in minutes, decomposed into data selection and fine-tuning time.}
    \label{fig:time_breakdown}
\end{figure*}

\subsection{Additional Time Overhead Results}
\label{sec:additional_time_overhead_results}
Figure~\ref{fig:time_breakdown} reports additional time overhead results for Qwen2.5-7B-Instruct and Mistral-Nemo-Instruct. These results show the same trend as the Llama-3-8B-Instruct analysis in Section~\ref{sec:efficiency_analysis}, which shows that TAIL consistently incurs a much lower total time cost than baseline methods across datasets and model families.
This advantage mainly comes from the selection stage, where TAIL avoids gradient computation, auxiliary training, and answer generation. Instead, it scores candidates through teacher-forced likelihood comparison with attention-guided aggregation.
STAFF, in contrast, introduces a non-trivial selection overhead because its speculative coreset construction requires fine-tuning a smaller model on the full training set to obtain a speculative score. Although the final selection step itself is lightweight, these preceding model-dependent stages make STAFF substantially more expensive than TAIL in the selection phase.
As a result, TAIL remains faster than both full-data fine-tuning and selection baselines while preserving strong downstream performance.

\subsection{Additional Quality-Cost Trade-off Results}
\label{sec:additional_quality-cost_trade-off_results}
\begin{figure*}[t]
    \centering
    \begin{subfigure}{0.9\linewidth}
        \centering
        \includegraphics[width=\linewidth]{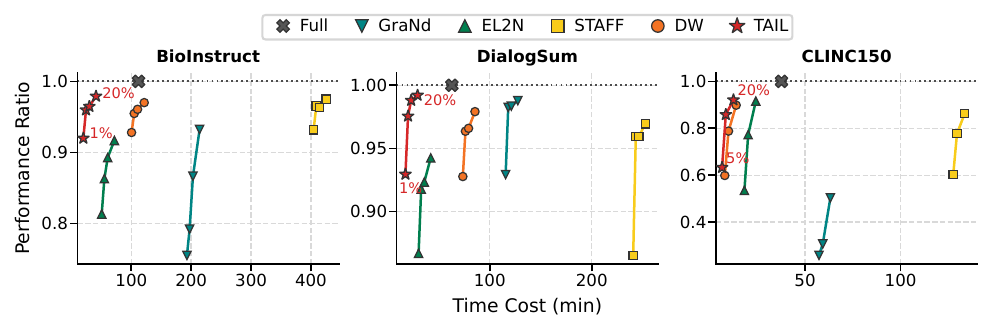}
        \caption{Qwen2.5-7B-Instruct.}
        \label{fig:quality_cost_tradeoff_qwen_total}
    \end{subfigure}
    \begin{subfigure}{0.9\linewidth}
        \centering
        \includegraphics[width=\linewidth]{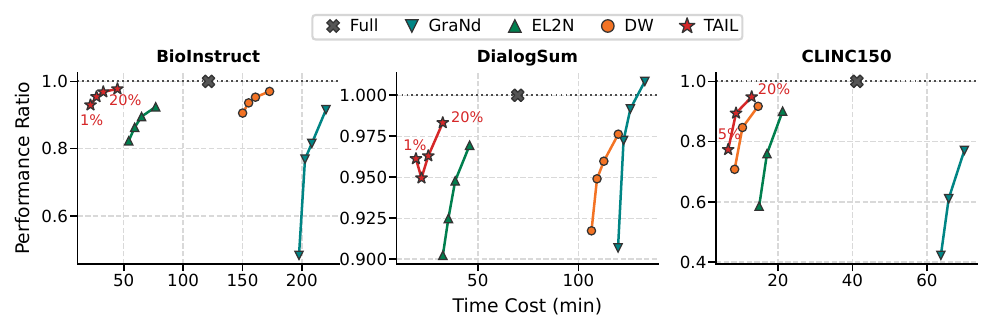}
        \caption{Llama-3-8B-Instruct.}
        \label{fig:quality_cost_tradeoff_llama_total}
    \end{subfigure}
    \begin{subfigure}{0.9\linewidth}
        \centering
        \includegraphics[width=\linewidth]{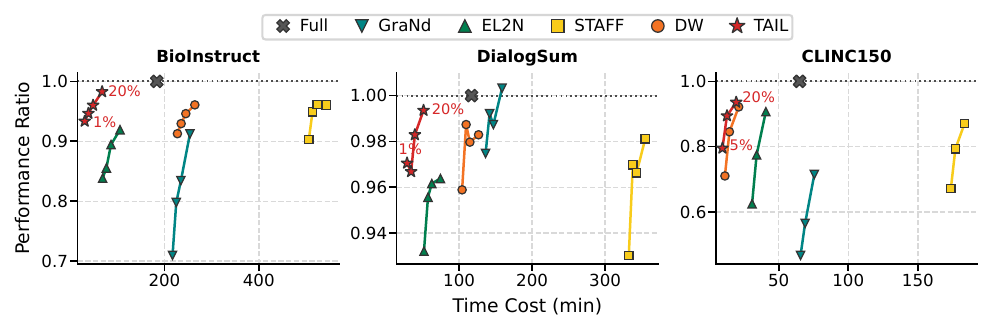}
        \caption{Mistral-Nemo-Instruct.}
        \label{fig:quality_cost_tradeoff_mistral_total}
    \end{subfigure}
    \caption{Quality-cost trade-offs across target models and datasets. The x-axis reports total time cost, including data selection and fine-tuning. The y-axis reports performance as a ratio to full-data fine-tuning. Each line represents a data selection method, and each point denotes a selection budget. Lines closer to the upper left achieve better downstream performance at lower cost. Numbers annotate the smallest and largest budgets for TAIL; budgets increase along each trajectory.}
    \label{fig:quality_cost_tradeoff}
\end{figure*}

Figure~\ref{fig:quality_cost_tradeoff} provides additional quality-cost trajectories across different target models and datasets. 
The same pattern generally holds beyond the setting analyzed in Section~\ref{sec:efficiency_analysis}, where TAIL is consistently located near the upper-left region, indicating that it preserves strong downstream performance with much lower total time cost. 
The advantage is especially clear on BioInstruct and CLINC150, where TAIL approaches the performance of full-data fine-tuning at a small fraction of the cost and surpasses the baselines across most budgets. 
On DialogSum, TAIL still remains among the most cost-effective choices because its selection stage avoids generation, gradient computation, and auxiliary model training. 
These results confirm that the quality-cost benefit of TAIL is robust across model families, task types, and selection budgets.

\subsection{Additional Baseline Comparison}
\label{sec:additional_baseline_comparison}
Table~\ref{tab:additional_baselines} reports results at all task--budget combinations for Llama-3-8B-Instruct. We compare the methods in Table~\ref{tab:main} with three additional baselines. 
Nuggets~\cite{li_oneshot_2024} scores each candidate demonstration by the fraction of anchors whose mean response log-likelihood it improves. MIWV~\cite{jiang_importanceaware_2026} scores each candidate as a query by the increase in its response loss when a retrieved demonstration is added. Instruction-Following Difficulty (IFD)~\cite{li_quantity_2024} divides the mean token loss of the candidate's response given its instruction by the mean token loss of the response alone.
TAIL has a higher mean than Nuggets, IFD, and MIWV at every evaluated budget on all three datasets. Among all eight methods, TAIL has the highest mean on BioInstruct and CLINC150 at every budget and on DialogSum at 1\%, while GraNd has the highest mean on DialogSum at 5\%, 10\%, and 20\%.

\begin{table*}[t]
\centering
\begingroup
\fontsize{9pt}{10.5pt}\selectfont
\setlength{\tabcolsep}{3pt}
\def\tailval#1#2{\mbox{#1{\fontsize{7pt}{8pt}\selectfont\textpm#2}}}
\begin{tabular}{@{}c|cccc|cccc|ccc@{}}
\toprule
\multirow{2}{*}{\textbf{Method}}
  & \multicolumn{4}{c|}{\textbf{BioInstruct}}
  & \multicolumn{4}{c|}{\textbf{DialogSum}}
  & \multicolumn{3}{c}{\textbf{CLINC150}} \\
\cmidrule(lr){2-5} \cmidrule(lr){6-9} \cmidrule(l){10-12}
  & 1\% & 5\% & 10\% & 20\%
  & 1\% & 5\% & 10\% & 20\%
  & 5\% & 10\% & 20\% \\
\midrule
Random
  & \tailval{40.39}{0.18} & \tailval{41.53}{0.22} & \tailval{42.26}{0.19} & \tailval{43.15}{0.23}
  & \tailval{36.70}{0.42} & \tailval{37.68}{0.26} & \tailval{38.12}{0.08} & \tailval{38.91}{0.17}
  & \tailval{62.38}{1.85} & \tailval{76.26}{0.40} & \tailval{83.28}{1.47} \\
GraNd
  & \tailval{21.67}{1.98} & \tailval{34.51}{0.29} & \tailval{36.61}{0.37} & \tailval{41.09}{0.15}
  & \tailval{36.31}{0.20} & \tailval{\textbf{38.94}}{0.31} & \tailval{\textbf{39.71}}{0.27} & \tailval{\textbf{40.38}}{0.11}
  & \tailval{38.65}{1.72} & \tailval{55.87}{0.28} & \tailval{70.51}{0.50} \\
EL2N
  & \tailval{36.95}{0.19} & \tailval{38.75}{0.18} & \tailval{40.18}{0.18} & \tailval{41.48}{0.09}
  & \tailval{36.13}{0.10} & \tailval{37.03}{0.23} & \tailval{37.95}{0.28} & \tailval{38.82}{0.20}
  & \tailval{53.58}{0.66} & \tailval{69.51}{0.30} & \tailval{82.42}{0.87} \\
Nuggets
  & \tailval{39.64}{0.14} & \tailval{39.38}{0.21} & \tailval{40.72}{0.19} & \tailval{42.06}{0.16}
  & \tailval{34.87}{0.13} & \tailval{36.20}{0.23} & \tailval{36.67}{0.20} & \tailval{37.03}{0.30}
  & \tailval{55.52}{0.61} & \tailval{64.35}{0.91} & \tailval{74.15}{0.35} \\
IFD
  & \tailval{33.14}{0.11} & \tailval{33.33}{0.23} & \tailval{33.58}{0.10} & \tailval{36.39}{0.04}
  & \tailval{33.03}{0.20} & \tailval{35.86}{0.17} & \tailval{36.97}{0.13} & \tailval{37.90}{0.27}
  & \tailval{\underline{67.84}}{1.35} & \tailval{76.12}{0.37} & \tailval{81.67}{0.19} \\
MIWV
  & \tailval{33.17}{0.09} & \tailval{40.35}{0.24} & \tailval{41.73}{0.06} & \tailval{43.07}{0.15}
  & \tailval{36.58}{0.17} & \tailval{37.39}{0.20} & \tailval{38.14}{0.18} & \tailval{39.10}{0.37}
  & \tailval{61.47}{0.06} & \tailval{69.64}{0.12} & \tailval{76.32}{0.41} \\
DW
  & \tailval{\underline{40.65}}{0.53} & \tailval{\underline{42.01}}{0.27} & \tailval{\underline{42.77}}{0.26} & \tailval{\underline{43.54}}{0.19}
  & \tailval{\underline{36.73}}{0.40} & \tailval{38.00}{0.21} & \tailval{38.43}{0.24} & \tailval{39.09}{0.17}
  & \tailval{64.76}{0.81} & \tailval{\underline{77.45}}{0.45} & \tailval{\underline{83.89}}{1.07} \\
TAIL
  & \tailval{\textbf{41.73}}{0.23} & \tailval{\textbf{42.83}}{0.15} & \tailval{\textbf{43.47}}{0.13} & \tailval{\textbf{43.88}}{0.12}
  & \tailval{\textbf{38.49}}{0.11} & \tailval{\underline{38.02}}{0.09} & \tailval{\underline{38.56}}{0.12} & \tailval{\underline{39.37}}{0.12}
  & \tailval{\textbf{70.75}}{0.63} & \tailval{\textbf{81.80}}{1.23} & \tailval{\textbf{86.73}}{0.60} \\
\bottomrule
\end{tabular}
\endgroup
\caption{Performance comparison of data selection methods across selection budgets on Llama-3-8B-Instruct. Entries are means $\pm$ standard deviations over three seeds. Bold and underlined values indicate the highest and second-highest means in each column, respectively. DW denotes Data Whisperer.}
\label{tab:additional_baselines}
\end{table*}

\subsection{Effect of Reversing the TAIL Ranking}
\label{sec:effect_of_reversing_the_tail_ranking}

We fine-tune Llama-3-8B-Instruct on the highest-scoring, lowest-scoring, and randomly selected BioInstruct subsets at four budgets (results are shown in Table~\ref{tab:reversed_ranking}). Selecting the highest-scoring examples yields the highest mean ROUGE-L at every budget. The lowest-scoring subsets fall below random selection at 1\%, 5\%, and 10\%. At 20\%, the lowest-scoring and random subsets yield nearly identical means (43.16 and 43.15). These results support using TAIL scores to rank examples for subset selection.

\subsection{Layer Choice and Selection Time for AGA}
\label{sec:layer_choice_and_selection_time_for_aga}

\paragraph{Layer choice on Qwen2.5-7B-Instruct.}
Table~\ref{tab:qwen_bio_attention} compares uniform aggregation with shallow-, middle-, and deep-layer attention on Qwen2.5-7B-Instruct. Middle-layer weighting yields a higher mean than uniform aggregation in all 11 task--budget settings and the highest mean in eight of them. Shallow-layer weighting achieves the highest mean on BioInstruct at 1\%, while deep-layer weighting leads on BioInstruct and CLINC150 at 10\%.

\begin{table*}[t]
\centering
\begingroup
\fontsize{9pt}{10.5pt}\selectfont
\setlength{\tabcolsep}{4pt}
\newcommand{\qwenval}[2]{%
  \mbox{#1\kern0.5pt{\fontsize{7pt}{8pt}\selectfont\textpm#2}}}
\begin{tabular}{@{}cc|ccccc@{}}
\toprule
\multirow{2}{*}{\textbf{Dataset}}
  & \multirow{2}{*}{\textbf{Budget}}
  & \multirow{2}{*}{Random}
  & \multicolumn{4}{c}{TAIL} \\
\cmidrule(lr){4-7}
  & & & w/o AGA & Shallow & Middle & Deep \\
\midrule
\multirow{4}{*}{BioInstruct}
  & 1\%  & \qwenval{40.48}{0.15} & \qwenval{39.64}{0.24}
         & \qwenval{\textbf{40.93}}{0.12} & \qwenval{\ul{40.87}}{0.18} & \qwenval{40.61}{0.01} \\
  & 5\%  & \qwenval{41.55}{0.22} & \qwenval{41.60}{0.19}
         & \qwenval{42.18}{0.16} & \qwenval{\textbf{42.64}}{0.20} & \qwenval{\ul{42.37}}{0.06} \\
  & 10\% & \qwenval{42.31}{0.18} & \qwenval{42.47}{0.18}
         & \qwenval{42.80}{0.07} & \qwenval{\ul{42.86}}{0.11} & \qwenval{\textbf{42.93}}{0.09} \\
  & 20\% & \qwenval{43.15}{0.23} & \qwenval{42.81}{0.10}
         & \qwenval{\ul{43.21}}{0.20} & \qwenval{\textbf{43.50}}{0.18} & \qwenval{42.82}{0.06} \\
\midrule
\multirow{4}{*}{DialogSum}
  & 1\%  & \qwenval{35.13}{0.27} & \qwenval{36.07}{0.22}
         & \qwenval{\ul{36.48}}{0.06} & \qwenval{\textbf{36.51}}{0.05} & \qwenval{36.40}{0.08} \\
  & 5\%  & \qwenval{36.90}{0.45} & \qwenval{37.68}{0.18}
         & \qwenval{37.79}{0.17} & \qwenval{\textbf{38.32}}{0.26} & \qwenval{\ul{37.87}}{0.06} \\
  & 10\% & \qwenval{37.70}{0.34} & \qwenval{38.43}{0.20}
         & \qwenval{\ul{38.57}}{0.12} & \qwenval{\textbf{38.81}}{0.44} & \qwenval{38.42}{0.28} \\
  & 20\% & \qwenval{38.43}{0.09} & \qwenval{38.55}{0.14}
         & \qwenval{38.62}{0.07} & \qwenval{\textbf{38.97}}{0.22} & \qwenval{\ul{38.86}}{0.10} \\
\midrule
\multirow{3}{*}{CLINC150}
  & 5\%  & \qwenval{53.02}{0.72} & \qwenval{55.16}{0.08}
         & \qwenval{54.68}{0.43} & \qwenval{\textbf{57.71}}{0.46} & \qwenval{\ul{55.78}}{1.41} \\
  & 10\% & \qwenval{71.12}{0.94} & \qwenval{74.78}{0.22}
         & \qwenval{77.70}{0.80} & \qwenval{\ul{78.25}}{0.68} & \qwenval{\textbf{78.30}}{0.31} \\
  & 20\% & \qwenval{82.15}{0.97} & \qwenval{82.18}{0.44}
         & \qwenval{83.22}{0.63} & \qwenval{\textbf{83.95}}{0.26} & \qwenval{\ul{83.23}}{0.51} \\
\bottomrule
\end{tabular}
\endgroup
\caption{Attention-guided aggregation (AGA) and layer choice on
Qwen2.5-7B-Instruct. The w/o AGA variant uses uniform token weights.
We report mean $\pm$ standard deviation over three seeds for ROUGE-L
on BioInstruct and DialogSum and exact-match accuracy (\%) on CLINC150.
Bold and underlined values indicate the highest and second-highest
means in each row, respectively.}
\label{tab:qwen_bio_attention}
\end{table*}

\paragraph{Selection time on Llama-3-8B-Instruct.}
Table~\ref{tab:weighting_selection_time} reports wall-clock time for data selection with Llama-3-8B-Instruct. Enabling attention weighting increases selection time by 2.68 min (14.8\%) on BioInstruct and 2.45 min (15.2\%) on DialogSum. On CLINC150, the two measured times differ by 0.08 min.

\begin{table*}[!tp]
\centering

\begin{minipage}[t]{0.49\textwidth}
\centering
\begingroup
\fontsize{9pt}{10.5pt}\selectfont
\setlength{\tabcolsep}{3pt}
\def\tailval#1#2{\mbox{#1{\fontsize{7pt}{8pt}\selectfont\textpm#2}}}
\begin{tabular}{@{}c|cccc@{}}
\toprule
\textbf{Method} & 1\% & 5\% & 10\% & 20\% \\
\midrule
Random
  & \tailval{\underline{40.39}}{0.18}
  & \tailval{\underline{41.53}}{0.22}
  & \tailval{\underline{42.26}}{0.19}
  & \tailval{43.15}{0.23} \\
Lowest
  & \tailval{39.87}{0.14}
  & \tailval{41.21}{0.11}
  & \tailval{42.03}{0.06}
  & \tailval{\underline{43.16}}{0.11} \\
Highest
  & \tailval{\textbf{41.73}}{0.23}
  & \tailval{\textbf{42.83}}{0.15}
  & \tailval{\textbf{43.47}}{0.13}
  & \tailval{\textbf{43.88}}{0.12} \\
\bottomrule
\end{tabular}
\endgroup
\caption{Effect of reversing the TAIL ranking on BioInstruct. Entries report mean ROUGE-L $\pm$ standard deviation over three seeds. Bold and underlined values indicate the highest and second-highest means in each column, respectively.}
\label{tab:reversed_ranking}
\end{minipage}
\hfill
\begin{minipage}[t]{0.49\textwidth}
\centering
\begingroup
\fontsize{9pt}{10.5pt}\selectfont
\setlength{\tabcolsep}{3pt}
\begin{tabular}{@{}lccc@{}}
\toprule
\textbf{Method}
  & \textbf{BioInstruct}
  & \textbf{DialogSum}
  & \textbf{CLINC150} \\
\midrule
TAIL (w/o AGA) & 18.10 & 16.12 & 4.74 \\
TAIL (w/ AGA)  & 20.78 & 18.57 & 4.66 \\
\bottomrule
\end{tabular}
\endgroup
\caption{Data selection time in minutes for TAIL with and without
attention-guided aggregation (AGA) on Llama-3-8B-Instruct.}
\label{tab:weighting_selection_time}
\end{minipage}

\end{table*}

\newcolumntype{C}[1]{>{\centering\arraybackslash}m{#1}}
\newcolumntype{L}[1]{>{\raggedright\arraybackslash}m{#1}}
\begin{table*}[t]
\centering
{
\fontsize{9pt}{10.5pt}\selectfont
\setlength{\tabcolsep}{2mm}
\begin{tabular}{C{0.1\linewidth}L{0.8\linewidth}}
\toprule
\multicolumn{2}{l}{\textbf{Prompt Templates for Data Selection}} \\
\midrule
\textbf{BioInstruct} &
\textbf{System Prompt} \newline
You are a medical expert. Given an input and an instruction, your objective is to respond with the correct and concise answer based on the provided context. Ensure clarity and accuracy in your answers. \newline
\#\#\# Guidelines for your response: \newline
1. **Ensure your responses are concise, clear, and focused on the provided instruction.** Provide clear, correct answers, without unnecessary elaboration. \newline
2. **Follow the logical order of questions.** Do not skip or merge responses. \newline
3. **Stay within the scope of the question.** Avoid additional commentary or unrelated details. \newline
Please respond to the question based on the given instructions and demonstration below. \newline
\newline
\textbf{User Prompt} \newline
Below are some demonstrations: \newline
Instruction: \texttt{<candidate sample instruction>} \newline
Input: \texttt{<candidate sample input>} \newline
Answer: \texttt{<candidate sample output>} \newline
\newline
**Strictly use the format specified below:**\newline
Question Answer: <Your answer to the Question.>\newline
\#\#\# Now, based on the biomedical demonstration provided, respond to the following biomedical question:\newline
Question: Instruction: "\texttt{<query sample instruction>}" Input: "\texttt{<query sample input>}" \newline
\newline
\textbf{Assistant Output} \newline
Here is the answer to the biomedical question: \newline
\newline
Question Answer: \texttt{<query sample answer>} \\

\midrule

\textbf{DialogSum} &
\textbf{System Prompt} \newline
You are an expert assistant. Your task is to provide clear, concise, and complete summaries for the given dialogues. Your summaries should accurately capture the main points of each dialogue. Avoid unnecessary details and ensure clarity.\newline
\#\#\# Guidelines for your response:\newline
1. **Summarize the dialogue concisely and fully**, ensuring all main points are captured.\newline
2. **Avoid adding extra commentary or irrelevant details** that are not part of the dialogue content.\newline
3. If a dialogue is unclear, incomplete, or lacks meaningful content, respond with "No valid content to summarize."\newline
4. **Ensure every summary field is filled out.** Leaving any field blank is not allowed.\newline
Please summarize the dialogue based on the given instructions and demonstration below. \newline
\newline
\textbf{User Prompt} \newline
Below are some demonstrations: \newline
Dialogue: \texttt{<candidate sample dialogue>} \newline
Summary: \texttt{<candidate sample summary>} \newline
\newline
**Strictly use the format specified below:** \newline
Dialogue Summary: <Your summary to the Dialogue.> \newline
\#\#\# Now, based on the provided dialogue, provide a concise and complete summary for the following dialogue: \newline
Dialogue: "\texttt{<query sample dialogue>}"
\newline
\newline
\textbf{Assistant Output} \newline
Here is the summary for the given dialogue: \newline
\newline
Dialogue Summary: \texttt{<query sample summary>} \\

\bottomrule
\end{tabular}
}
\caption{Prompt templates for BioInstruct and DialogSum.}
\label{tab:selection_prompts_01}
\end{table*}

\begin{table*}[t]
\centering
{
\fontsize{9pt}{10.5pt}\selectfont
\setlength{\tabcolsep}{2mm}
\begin{tabular}{C{0.1\linewidth}L{0.8\linewidth}}
\toprule
\multicolumn{2}{l}{\textbf{Prompt Templates for Data Selection}} \\
\midrule
\textbf{CLINC150} &
\textbf{System Prompt} \newline
You are an intent classification assistant. Given a user utterance, classify it into the correct intent label. \newline
\#\#\# Guidelines for your response: \newline
1. **Return exactly one intent label for each utterance.** The number of output lines must match the number of input utterances. \newline
2. **Use the required output format shown below.** Do not skip, merge, reorder, or summarize utterances. \newline
3. **Output only intent labels.** Do not include explanations, markdown, or any text other than the required output format. \newline
Please classify the utterance based on the given instructions and demonstration below. \newline
\newline
\textbf{User Prompt} \newline
Below are some demonstrations: \newline
Utterance: \texttt{<candidate sample utterance>} \newline
Intent: \texttt{<candidate sample intent>} \newline
\newline
**Strictly use the format specified below:** \newline
Utterance Intent: <intent\_label> \newline
\#\#\# Now, based on the provided demonstration, classify the following utterance: \newline
Utterance: "\texttt{<query sample utterance>}"
\newline
\newline
\textbf{Assistant Output} \newline
Here is the intent label: \newline
\newline
Utterance Intent: \texttt{<query sample intent>} \\
\bottomrule
\end{tabular}
}
\caption{Prompt template for CLINC150.}
\label{tab:selection_prompts_02}
\end{table*}

\end{document}